\documentclass[letterpaper, 10 pt, conference]{ieeeconf}  

\IEEEoverridecommandlockouts                              

\usepackage{amsmath}
\usepackage{amssymb}
\usepackage{booktabs}
\usepackage{graphicx}
\usepackage{xcolor}
\usepackage{url}
\usepackage{tikz}
\usepackage{booktabs,tabularx}
\usepackage{cite}

\usepackage{cleveref}
\newcommand{\cmark}{\ensuremath{\checkmark}}%
\newcommand{\xmark}{\ensuremath{\times}}%

\newcommand{\method}{SpeechForcing}

\newcommand{\figureplaceholder}[2]{%
  \includegraphics[width=\linewidth]{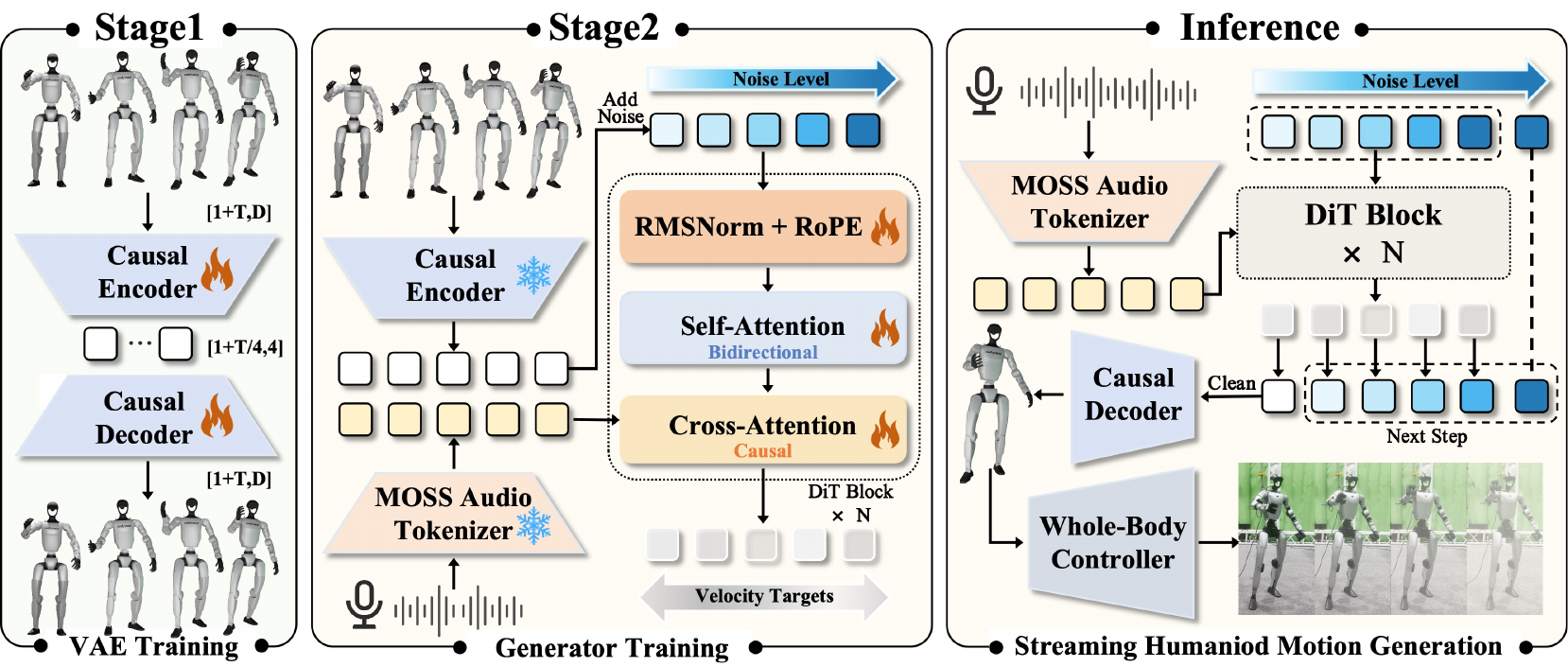}}

\title{\LARGE \bf
SpeechForcing: Streaming Co-Speech Motion Generation for \\Humanoid Robots
}

\author{
\authorblockN{Chengqun~Yang$^1$\textsuperscript{*}, Fulong~Liu$^1$\textsuperscript{*}, Liang~Xu$^2$, Tengjie~Zhu$^1$, Xuefeng~Lu$^3$, Fei~Shi$^3$, Siyuan~Fan$^3$, Weijie~Dong$^3$,\\ Yao~Mu$^1$ and Yichao~Yan$^{1\dagger}$}
\\
\authorblockA{$^1$Shanghai Jiao Tong University \quad
$^2$Zhongguancun Academy, Beijing \quad
$^3$ZTE} 
\\
\authorblockA{{\tt\small Project Page: \url{https://rex0191.github.io/SpeechForcing/}}}
}

\begin{document}

\maketitle
\thispagestyle{empty}
\pagestyle{empty}

\renewcommand{\thefootnote}{}
\renewcommand{\footnoterule}{%
  \vspace*{-3pt} 
  \hrule width 2in height 0.4pt 
  \vspace*{2pt} 
}

\footnotetext{%
\parbox[t]{2in}{%
\hbox to \linewidth{$\dagger$ Corresponding author, {*} Equal contribution}
}}

\begin{abstract}
Generating expressive humanoid motion from speech is essential for natural human-robot interaction. 
While recent methods have begun to generate motion directly for robot embodiments, achieving coherent and responsive motion during continuous speech remains challenging. 
Existing approaches typically rely on window-based generation, which is fundamentally ill-suited for causal streaming. 
To bridge this gap, we present SpeechForcing, a causal speech-to-humanoid motion generation framework that models executable motion directly in the target robot space. 
We first convert human co-speech motion into humanoid joint trajectories to learn directly from the resulting robot motion distribution. 
To facilitate robot-space sequence modeling, we introduce a novel representation of humanoid motion.
For streaming speech conditioning, SpeechForcing extracts compact semantic-acoustic tokens and jointly models the incoming audio, motion history, and future trajectories within a causal generative sequence. 
At its core, a forcing-based formulation progressively predicts future states conditioned on previously generated motion. 
This enables coherent, arbitrary-length synthesis without the computational overhead of regenerating past frames. 
Extensive experiments demonstrate competitive motion quality and speech-motion synchronization, alongside improvements in temporal continuity and generation efficiency. Real-world experiments further validate the continuous execution of this framework on physical humanoid robots.

\end{abstract}

\section{Introduction}
\label{sec:intro}
As humanoid robots increasingly take on roles as public speakers, interactive guides, and everyday companions, expressive social behavior has become paramount.
A critical component of this interaction is the ability to generate expressive, synchronized body motion from continuous speech. For a robot to engage an audience effectively, it must fluidly translate an incoming stream of speech into coordinated whole-body gestures in real time, maintaining both semantic correspondence and temporal coherence over prolonged interactions. Unlike offline animation or digital avatars, physical humanoids face stringent constraints: the generated motion must strictly conform to the robot’s specific physical embodiment and be computed with low latency to support continuous and online execution.

Most existing co-speech motion generation methods~\cite{beat,emage,gesturelsm} are tailored for digital humans, where motion is represented using human kinematic parameters. Deploying these models on physical robots typically requires a complex retargeting stage to map human kinematics~\cite{araujo2025retargeting,yang2025omniretarget} to specific robot joint configurations, often leading to a loss of expressiveness or physical violations. Recent pioneering works~\cite{yoon2019robots,wang2026robogesture,physdrift,proact} have bypassed this bottleneck by directly learning motion distributions in the target robot configuration space. However, addressing embodiment adaptation represents only a partial solution; real-world physical interaction fundamentally demands streaming motion synthesis synchronized with continuously arriving speech.
\begin{figure}[t]
    \centering
    \includegraphics[width=\linewidth]{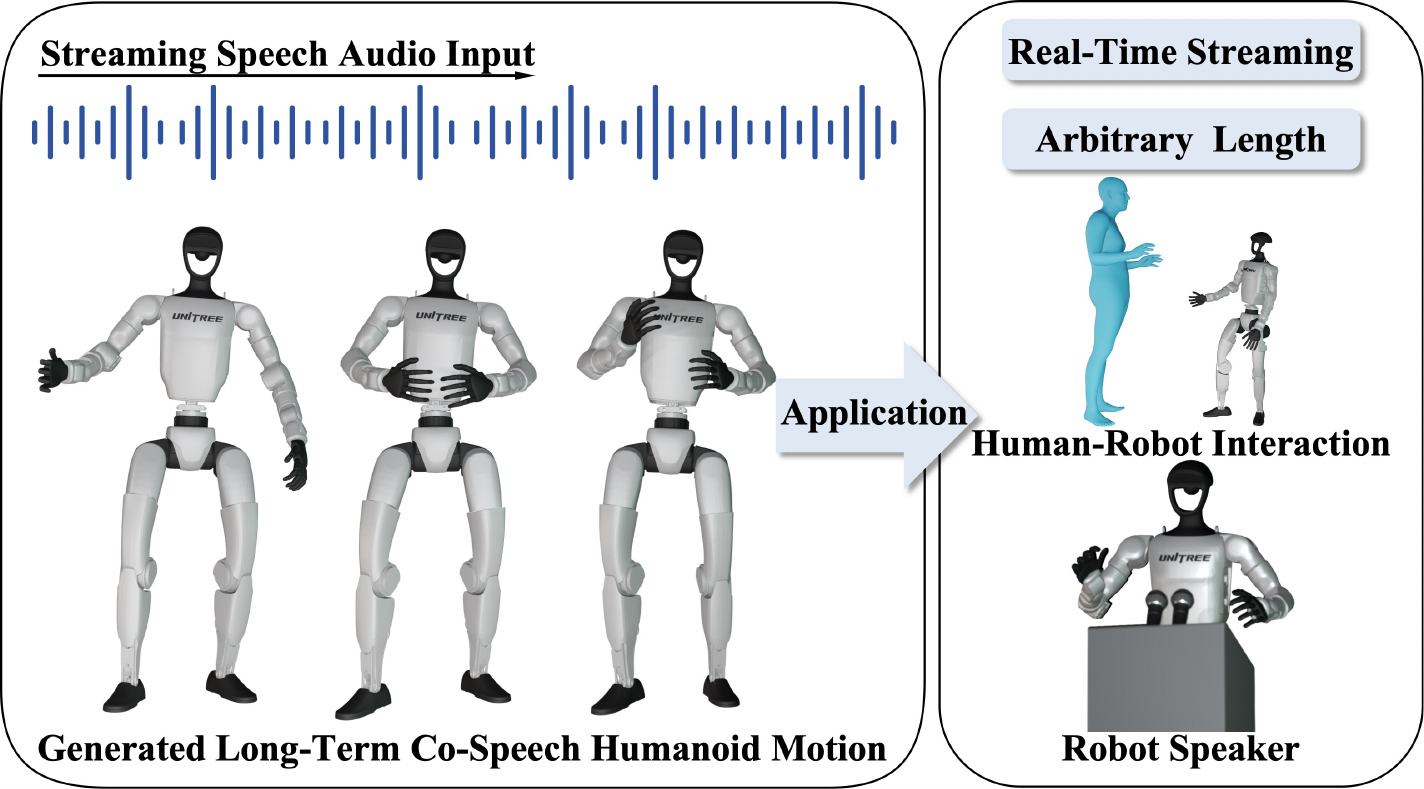}
    \caption{SpeechForcing enables real-time co-speech motion generation for humanoid robots, supporting human-robot interaction and public speaking.}
    \label{fig:teaser}
\end{figure}
Online co-speech generation~\cite{livegesture,miburi} has seen rapid progress in digital avatars through causal architectures, streaming motion tokenizers, and sequential generative models, proving that coherent gestures can be produced without observing a complete speech utterance. However, transferring this capability to physical humanoids is highly non-trivial. Current humanoid-oriented generative models~\cite{huang2026omg,physdrift} typically operate on fixed-length motion segments or rely on iterative generation procedures. Applying these models to continuous speech streams requires overlapping inference windows, repeated processing of motion context, or the stitching together of independently generated segments. These operations introduce significant computational redundancy and accumulate temporal inconsistencies, leading to jerky or unnatural robotic movements over long sequences.

To address these limitations, we frame speech-driven humanoid motion fundamentally as a causal generative sequence modeling problem. During real-time interaction, the robot only has access to a prefix of the ongoing speech signal, while its previously executed movements constitute a fixed motion history. Therefore, future motion should be dynamically inferred from the newly arriving speech and the accumulated state, without the computational burden of repeatedly regenerating past frames. This perspective naturally casts continuous speech-to-humanoid motion as a sequence continuation task: as new audio information becomes available, the model progressively extends the robot's trajectory while rigidly anchoring it to the committed generated history.

Building on this perspective, we introduce \textbf{SpeechForcing}, a causal speech-to-humanoid motion generation framework that directly models executable motion in the target robot space. To bridge the data gap, we first convert human co-speech motion datasets into executable humanoid joint trajectories. Furthermore, we introduce a tailored humanoid motion representation for causal generative modeling of humanoid trajectories. This moves human-to-robot retargeting to the data preparation stage, enabling the generative model to learn directly from the resulting robot motion distribution. For continuous speech conditioning, we utilize a pretrained streaming tokenizer to extract compact semantic-acoustic tokens, which efficiently capture complementary linguistic and acoustic cues from the continuously arriving audio.

At the core of SpeechForcing is a forcing-based causal generation formulation. Instead of independently generating successive windows, our model jointly processes incoming speech tokens, the committed robot motion history, and future states to progressively predict upcoming motion. Already generated states are preserved as the motion history grows, while new speech seamlessly guides future generation. This formulation enables arbitrary-length, coherent synthesis without the computational overhead of regenerating past frames, providing a natural correspondence between causal generation and streaming robot execution.

We extensively evaluate SpeechForcing across perceptual motion quality, speech-motion synchronization, temporal continuity, and generation efficiency. The results demonstrate that our framework achieves highly competitive generation quality while producing coherent long sequences with substantially reduced redundant computation. Furthermore, we deploy the generated trajectories on physical humanoid robots, validating seamless, continuous motion execution under streaming speech input.

Our contributions are as follows:

\begin{itemize}
    \item We present \textbf{SpeechForcing}, to our knowledge, the first end-to-end causal streaming speech-driven humanoid motion generation framework.
    \item We introduce a tailored humanoid motion representation and pair it with a latent diffusion-forcing model that jointly models semantic-acoustic speech tokens, committed motion history, and future humanoid trajectories in a unified causal sequence to enable coherent, arbitrary-length streaming generation.
    \item Extensive simulation experiments and real-world physical humanoid deployments demonstrate that \textbf{SpeechForcing} achieves competitive performance in motion quality, speech synchronization, temporal smoothness, and streaming efficiency compared to existing methods.
    
\end{itemize}

\begin{figure*}[t]
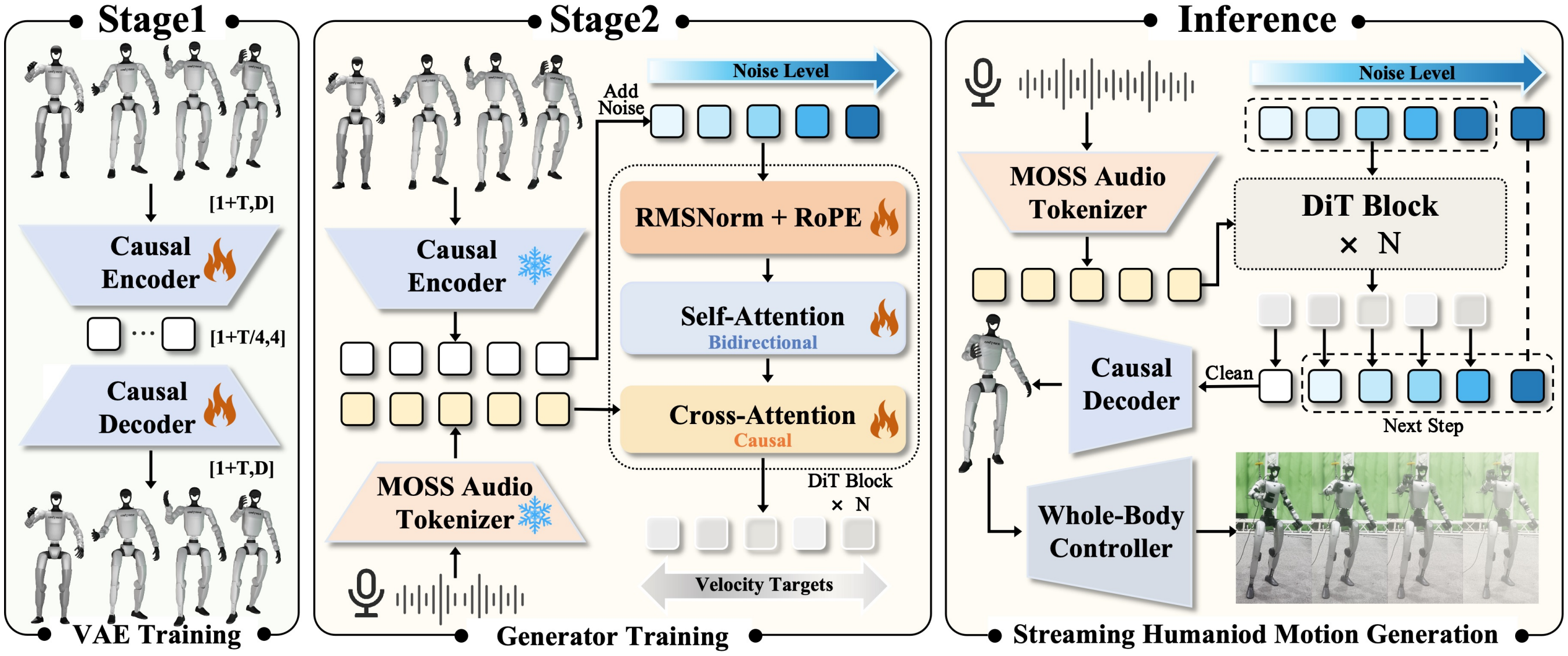

    \centering
    \figureplaceholder{6.1cm}{}
    \caption{Overview of SpeechForcing.
    Stage~1 trains a causal motion VAE to learn compact robot-native latents
    for incremental decoding.
    Stage~2 freezes the VAE and audio tokenizer and trains a speech-conditioned
    diffusion-forcing transformer with position-dependent noise and perturbed
    history to enable coherent streaming motion generation.
    During streaming inference, a moving denoising horizon progressively
    commits clean latents, which are decoded into motion references for
    whole-body tracking, enabling continuous execution on Unitree G1. The bidirectional attention is restricted
    to the exposed motion prefix, speech conditioning is
    limited to the available audio prefix, and committed
    motion remains unchanged.}
    \label{fig:overview}
    \vspace{-1em}
\end{figure*}

\section{Related Work}
\label{sec:related}

\subsection{Co-Speech Motion Generation}

Data-driven co-speech generation has progressed from recurrent prediction conditioned on speech, text, and speaker identity~\cite{yoon2020speech} to latent-variable models that capture the one-to-many mapping from speech to gesture~\cite{li2021audio2gestures}.  
Large-scale datasets such as BEAT~\cite{beat} further enable the study of semantic, emotional, and speaker-dependent motion.  Recent systems improve holistic gesture synthesis through masked modeling, diffusion, state-space architectures, and latent shortcuts~\cite{emage,diffsheg,xu2024mambatalk,gesturelsm}.  
Other approaches disentangle content and rhythm~\cite{disco}, emphasize frame-level semantics~\cite{zhang2025semtalk}, or introduce contrastive semantic grounding~\cite{semconflow}. 
More broadly, motion-language alignment has also been investigated through human motion-text retrieval benchmarks~\cite{guo2022generating,plappert2016kit,liu2026mrbench}.
These advances primarily target human skeletons or digital avatars; physical deployment still requires morphology-changing retargeting, and clip-level generation does not by itself provide a causal interface for continuous speech.  
Our work instead focuses on smooth motion in the target robot space and its progressive generation from incoming audio.

\subsection{Causal and Streaming Motion Generation}

Diffusion models~\cite{ho2020denoising} have been adopted for co-speech motion synthesis, with DiffSHEG targeting real-time holistic gesture generation~\cite{diffsheg}.
Recent methods further explore streaming generation: LiveGesture explicitly supports causal, zero-look-ahead synthesis~\cite{livegesture}, while StreamTalk adopts a segment-wise generate--retrieve--refine pipeline guided by key poses retrieved from a motion database~\cite{zhang2026streamtalk}.
For robots responding to streaming speech, real-time throughput alone is insufficient: window-based methods~\cite{gesturelsm,diffsheg} that require complete audio windows must accumulate the first window before generating motion, introducing a startup delay that limits responsiveness. Causal execution further requires conditioning only on the available speech prefix and preserving motion already committed for execution.

Diffusion Forcing~\cite{chen2024diffusion} provides a framework for generative sequence modeling with independent per-token noise levels, allowing future states to be denoised without fully re-noising the past.
FloodDiffusion adapts this paradigm to streaming human motion generation under time-varying text prompts~\cite{cai2026flooddiffusion}, while DiscoForcing combines causal music encoding with diffusion forcing for real-time audio-driven character control~\cite{ji2026discoforcing}.
Building on these advances, SpeechForcing addresses streaming co-speech generation directly in the target humanoid motion space.
We explicitly align semantic-acoustic speech tokens with causal motion latents and progressively generate future trajectories while preserving committed motion as fixed history.
This formulates arbitrary-length humanoid motion generation as causal sequence continuation, extending the trajectory as new speech arrives without regenerating committed motion.

\subsection{Humanoid Motion Generation and Control}

Early work learned co-speech gestures directly for humanoid
robots~\cite{yoon2019robots}, while recent methods more explicitly address the embodiment gap in humanoid co-speech
generation~\cite{physdrift,wang2026robogesture}.  
Retargeting systems map human motion to robot-specific
kinematics~\cite{araujo2025retargeting,pan2025spider}, and generalist models such as OMG connect multiple modalities to humanoid control~\cite{huang2026omg}.  
In parallel, expressive whole-body trackers make diverse reference trajectories increasingly executable~\cite{ji2024exbody2,luo2025sonic}.
These components address embodiment or execution, but not causal motion
generation from an ongoing speech stream.  
SpeechForcing moves retargeting to data preparation, trains a kinematically supervised causal VAE on a 223-D humanoid motion representation, and learns a forcing model in its latent
space.

\section{Method}
\label{sec:method}

\subsection{Problem Formulation}

We study streaming speech-to-humanoid motion generation. Given progressively
available speech $a_{1:S}$, our goal is to incrementally produce continuous
motion references $q_{1:T}$ for whole-body tracking on the Unitree G1.
Each reference frame is represented by
\begin{equation}
q_t=[p_t,\;r_t,\;\theta_t],
\end{equation}
where $p_t\in\mathbb{R}^3$ is the root position, $r_t$ is a unit root
quaternion, and $\theta_t\in\mathbb{R}^{29}$ contains actuated joint positions.
Generation is conditioned on the available speech context and previously generated motion.

Supporting temporally coherent generation and downstream tracking requires
a motion representation that captures humanoid geometry and temporal
evolution while allowing recovery of robot configurations. We therefore construct robot-native features $x_{1:T}$ that combine joint configurations, local body geometry, and temporal increments.

As shown in Fig.~\ref{fig:overview}, SpeechForcing first learns a causal motion VAE over these features to support compact latent modeling and incremental decoding. 
We then freeze the VAE and train a speech-conditioned diffusion-forcing transformer for streaming motion generation.
During inference, a moving denoising horizon progressively commits clean latents, which are decoded into G1 motion references for whole-body tracking.

\subsection{Humanoid Motion Representation}
\label{sec:representation}

We combine robot joint coordinates with local body geometry and temporal increments to represent both humanoid configurations and their evolution.
Given a retargeted humanoid trajectory, forward kinematics yields the world positions $b_t^n$ of the root ($n=0$) and $B$ articulated links. 
Let $h_t$ denote the yaw component of $r_t$ and $R(h_t)$ its rotation matrix. We define
\begin{equation}
\begin{aligned}
d_t &= \Pi_{xy}R(h_{t-1})^\top(p_t-p_{t-1}), \\
\delta h_t &= h_{t-1}^{-1}\otimes h_t, \\
\bar b_t^n &= R(h_t)^\top
\left(b_t^n-[p_t^x,p_t^y,0]^\top\right), \\
\delta\bar b_t^n &= \bar b_t^n-\bar b_{t-1}^n, \\
\bar r_t &= h_t^{-1}\otimes r_t,
\end{aligned}
\label{eq:representation_components}
\end{equation}
where $\Pi_{xy}$ selects horizontal components and $\otimes$ denotes quaternion multiplication. The resulting feature is
\begin{equation}
x_t=[d_t,\;\rho_6(\delta h_t),\;
\bar b_t^{0:B},\;\delta\bar b_t^{0:B},\;
\rho_6(\bar r_t),\;\theta_t],
\label{eq:representation}
\end{equation}
where $\rho_6$ is the continuous 6-D rotation representation. For G1, the 30 body positions and 29 actuated joints give a 223-D feature, with its components summarized in Table~\ref{tab:representation}.

\begin{table}[t]
\centering
\caption{Layout of the 223-D humanoid motion representation.}
\label{tab:representation}
\small
\begin{tabularx}{\columnwidth}{@{}>{\raggedright\arraybackslash}Xcc@{}}
\toprule
Feature block & Slice & Dim. \\
\midrule
Heading-frame root $xy$ increment
    & $[0,2)$ & 2 \\
Heading increment (6-D)
    & $[2,8)$ & 6 \\
Heading-normalized body positions ($30\times3$)
    & $[8,98)$ & 90 \\
Body-position increments ($30\times3$)
    & $[98,188)$ & 90 \\
Heading-stripped root tilt (6-D)
    & $[188,194)$ & 6 \\
Actuated joint positions
    & $[194,223)$ & 29 \\
\midrule
Total & & 223 \\
\bottomrule
\end{tabularx}
\end{table}

This representation removes absolute horizontal translation and heading while preserving height, local geometry, and joint configuration. 
Explicit temporal increments expose frame-to-frame changes to the learning objective.
We compute these increments over complete recordings before sampling windows to preserve motion continuity at crop boundaries.
To recover $q_t$, we integrate root and heading increments from an initial world anchor, obtain root height from $\bar b_t^0$, and combine the recovered heading with $\bar r_t$. Joint positions are read directly from $\theta_t$; the body-position blocks provide geometric supervision.

\subsection{Training Stage I: Causal Motion VAE}
\label{sec:vae}

The first stage learns a compact motion space with a temporal encoder
$\mathcal{E}$ and decoder $\mathcal{D}$ built from causal convolutions and
residual blocks. The encoder maps normalized features $x_{1:T}$ to a
Gaussian posterior $q_\phi(z\mid x)$ with 4-D continuous latents and a temporal
compression factor $R=4$. Following the first-frame convention in
Fig.~\ref{fig:overview}, the first latent decodes to one motion frame and
each subsequent latent produces four frames. Thus, $L$ latents decode to
$1+R(L-1)$ frames; reconstruction losses cover only valid available frames.

We train the VAE with
\begin{equation}
\begin{aligned}
\mathcal{L}_{\mathrm{VAE}}={}&
\lambda_{\mathrm{rec}}\mathcal{L}_{\mathrm{feat}}(\hat x,x)
+\mathcal{L}_{\mathrm{kin}}(\hat x,x;q_1)\\
&+\lambda_{\mathrm{KL}}D_{\mathrm{KL}}
\bigl(q_\phi(z\mid x)\,\|\,\mathcal{N}(0,I)\bigr),
\end{aligned}
\label{eq:vae_loss}
\end{equation}
where $\mathcal{L}_{\mathrm{feat}}$ averages masked Smooth-$L_1$ errors within
each of the six normalized feature blocks and then averages the blocks
equally, preventing high-dimensional body features from dominating root
and joint reconstruction. The embodiment-aware term
$\mathcal{L}_{\mathrm{kin}}$ supervises root pose, joint and link positions,
their temporal derivatives, and consistency between explicit body features
and differentiable forward kinematics. These terms constrain both pose
geometry and temporal evolution. After training, we freeze the EMA VAE and
use its posterior means as deterministic generator targets.

\subsection{Training Stage II: Speech-Conditioned Diffusion Forcing}
\label{sec:forcing}

With the motion VAE frozen, we train a speech-conditioned diffusion-forcing
transformer for progressive latent generation. A frozen OpenMOSS Audio
Tokenizer Nano~\cite{gong2026moss} encodes speech into 16 discrete code
streams at 12.5\,Hz. Their embeddings are aggregated and projected into
conditioning features $c$, then aligned with the latent timestamps of
30\,FPS motion under the VAE's first-frame convention. The generator
comprises eight DiT blocks with RMSNorm, rotary positional embeddings,
bidirectional motion self-attention, and causal speech cross-attention.
Motion self-attention operates within the exposed generation prefix,
while each latent cross-attends to a bounded speech history ending at
its aligned timestamp.

Following latent diffusion forcing~\cite{ji2026discoforcing}, we train on
intermediate configurations of a progressive denoising process. For each
sequence with $L_{\mathrm{valid}}$ valid latents, we sample a global
progress variable $\tau$ and assign position-dependent noise levels:
\begin{equation}
\begin{aligned}
\tau &\sim\mathcal{U}(0,L_{\mathrm{valid}}/C),\\
k_i(\tau)&=\operatorname{clip}\left(1+\frac{i}{C}-\tau,0,1\right),
\end{aligned}
\label{eq:noise_schedule}
\end{equation}
where $i$ indexes latent positions from zero and $C$ controls the
denoising-band width. At a fixed $\tau$, noise levels are nondecreasing
along the sequence, forming clean history ($k_i=0$), an active denoising
band ($0<k_i<1$), and pure-noise future ($k_i=1$). Sampling $\tau$ shifts
this frontier across temporal positions.

To reproduce the prefix visibility used during generation, we restrict
the denoiser input to
\begin{equation}
E=\min\left(L_{\mathrm{valid}},\lfloor C\tau\rfloor+1\right),
\qquad H=\max(E-C,0),
\label{eq:forcing_prefix}
\end{equation}
where $[0,H)$ denotes history and $[H,E)$ the active region.
All positions $i\ge E$ and their aligned speech features are excluded,
allowing bidirectional attention within the available prefix.

To support continuation from imperfect generated motion, we perturb
history with probability $p_h=0.5$. Two perturbations are sampled with
equal probability: assigning independent noise levels
$k_i\sim\mathcal{U}(0,1)$ to history positions $i<H$, or fully noising
older history while applying a randomized noise ramp to the most recent
$\min(H,C)$ history tokens. The ramp decreases toward the active boundary,
retaining more information in recent motion. These levels overwrite the
original history noise levels, exposing the generator to context of
varying reliability as a stochastic approximation to rollout history.

Given the resulting noise levels, clean latents $z_i$, and Gaussian noise
$\epsilon_i\sim\mathcal{N}(0,I)$, we construct noisy inputs and
noise-to-data velocity targets:
\begin{equation}
\tilde z_i=(1-k_i)z_i+k_i\epsilon_i,
\qquad v_i^\star=z_i-\epsilon_i.
\label{eq:latent_path}
\end{equation}
The velocity is defined in the direction of decreasing noise.
Let $\hat v=v_\theta(\tilde z_{<E},\mathbf{k}_{<E},c_{<E})$ denote the
predicted velocities. We supervise the active region
$\mathcal{A}=\{H,\ldots,E-1\}$ and perturbed history
$\mathcal{H}=\{i<H\mid k_i>0\}$ through
\begin{equation}
\mathcal{L}_{\mathrm{force}}=\mathbb{E}\left[
\|\hat v-v^\star\|_{\mathcal{A}}^2
+\lambda_h\|\hat v-v^\star\|_{\mathcal{H}}^2
\right].
\label{eq:forcing_loss}
\end{equation}
The two masked errors are normalized separately over selected tokens and
latent dimensions before batch averaging; an empty history mask
contributes zero. We use $\lambda_h=1$ and audio condition dropout with
probability $0.1$. Optimization is performed entirely in the frozen VAE
latent space.
\subsection{Streaming Inference and Humanoid Execution}
\label{sec:inference}
Following  previous diffusion-forcing methods~\cite{cai2026flooddiffusion,ji2026discoforcing}, we define causality with respect to the speech prefix available at each online update.
All speech conditioning supplied to the denoiser is computed
from this prefix, in addition to the timestamp-based
cross-attention restriction described above.
The exposed motion prefix consists of committed history
$[0,H)$ and an uncommitted denoising region $[H,E)$.
At inference, the latter contains noisy motion hypotheses
initialized from Gaussian noise, rather than observed
future motion.
Bidirectional self-attention operates within this exposed
prefix to jointly refine the uncommitted continuation;
positions $i \geq E$ and their aligned speech features
remain excluded.
Once a latent reaches $k_i=0$, its value is committed
and kept fixed, and only committed latents are passed
to the causal decoder.
Thus, subsequent updates may refine the uncommitted
continuation, but cannot revise previously emitted motion.
At inference, motion latents are initialized with Gaussian noise and
progressively denoised according to Eq.~\eqref{eq:noise_schedule}.
At iteration $n$, we set $\tau_n=n/N_d$ and $k_i^n=k_i(\tau_n)$,
where $N_d$ specifies the number of integration steps per unit of
denoising progress. Euler updates take the form
\begin{equation}
\begin{aligned}
\Delta k_i^n&=\max(k_i^n-k_i^{n+1},0),\\
z_i^{n+1}&=z_i^n+\Delta k_i^n\hat v_i^n.
\end{aligned}
\label{eq:streaming_update}
\end{equation}
The conditional velocity $\hat v^n$ is evaluated on the prefix ending
at the furthest position with $\Delta k_i^n>0$, together with its
aligned speech context.
With $C=5$ and $N_d=10$, one new latent is released every two
iterations after initial denoising until the target length is reached.

Training and inference share the noise schedule, velocity parameterization,
and prefix visibility. Training samples frontier positions randomly,
whereas inference traverses them sequentially; history perturbation
supports continuation from imperfect generated context. For fixed aligned
audio codes and initial noise, offline sampling and incremental emission
produce identical latent trajectories. This equivalence applies to the
moving-horizon sampler. 

Committed latents are incrementally decoded using cached causal
convolutional features. The first latent produces one motion frame,
and each subsequent latent produces four. For a target duration of
$T^\star$ frames, we generate
$L^\star=1+\lceil(T^\star-1)/4\rceil$ latents and trim surplus frames.
After de-normalization, horizontal root translation and heading are
recovered by integrating temporal increments from an initial world anchor.
Root height, tilt, and joint positions are recovered from their
corresponding feature blocks.

For physical execution, we use the pretrained SONIC
controller~\cite{luo2025sonic} to track the generated G1 references.
The trajectories are resampled to 50\,Hz using linear interpolation for
root translations and joint angles and spherical interpolation for root
orientations. SONIC's robot-motion encoder embeds reference joint positions
and estimated velocities from a sliding reference window into a motion
token. Conditioned on this token and robot proprioception, the policy
predicts joint actions $u_t\in\mathbb{R}^{29}$ at 50\,Hz. These actions are
mapped to joint-position targets and executed through a 500\,Hz PD loop:
\begin{equation}
\begin{aligned}
\theta^{\mathrm{cmd}}_{t,j}
&=\theta^{\mathrm{def}}_j+s_j u_{t,\sigma(j)},\\
\tau^{\mathrm{cmd}}_{t,j}
&=K^p_j(\theta^{\mathrm{cmd}}_{t,j}-\theta_{t,j})
-K^d_j\dot\theta_{t,j}.
\end{aligned}
\label{eq:whole_body_control}
\end{equation}
Here $\theta^{\mathrm{def}}_j$ is the default joint angle, $s_j$ is the
action scale, and $\sigma(j)$ identifies the policy index corresponding
to hardware joint $j$. The gains $K^p_j,K^d_j$ regulate tracking using
the measured joint states $(\theta_{t,j},\dot\theta_{t,j})$.
Short interpolated transitions connect generated motion to the fallback
pose at speech boundaries.

\begin{table}[t]
\centering
\caption{Speaker-2 motion-generation results on the humanoid-retargeted
BEAT2 test set. BC uses the train-calibrated G1 protocol, and L1Div uses
world-space G1 FK. FGD is reported in units of $10^{-2}$.  Best and
second-best results are shown in bold and underlined, respectively.}
\label{tab:main}
\scriptsize
\setlength{\tabcolsep}{2.0pt}
\begin{tabular*}{\linewidth}{@{\extracolsep{\fill}}lcccc@{}}
\toprule
Method & Causal & FGD$\downarrow$ ($\times 10^{-2}$) & BC$\uparrow$ &
L1Div$\rightarrow$ \\
\midrule
GT & -- & -- & 0.686 & 6.448 \\
\midrule
CaMN~\cite{beat} & \xmark & 44.898 & 0.621 & 1.021 \\
DisCo~\cite{disco} & \xmark & 42.288 & 0.660 & 1.072 \\
DiffSHEG~\cite{diffsheg} & \xmark & 63.215 & 0.563 & 1.240 \\
EMAGE~\cite{emage} & \xmark & 52.287 & 0.695 & 51.910 \\
MambaTalk~\cite{xu2024mambatalk} & \xmark & 28.195 & 0.779 & 14.799 \\
SynTalker~\cite{chen2024enabling} & \xmark & \underline{19.068} & 0.724 & 8.692 \\
SemTalk~\cite{zhang2025semtalk} & \xmark & 21.754 & 0.765 & \textbf{7.106} \\
GestureLSM~\cite{gesturelsm} & \xmark & 57.126 & \textbf{0.811} & 3.605 \\
MIBURI~\cite{miburi} & \cmark & 36.080 & 0.770 & 22.578 \\
StreamTalk~\cite{zhang2026streamtalk} & \xmark & 20.579 & 0.711 & \underline{7.296} \\
\midrule
\textbf{\method{} (ours)} & \cmark & \textbf{8.902} & \underline{0.807} & 8.299 \\
\bottomrule
\end{tabular*}

\end{table}
\section{Experiments}
\label{sec:experiments}

\subsection{Dataset and Evaluation Protocol}

We evaluate our framework on the English subset of the BEAT2 dataset~\cite{emage}, which contains high-quality co-speech gesture sequences from 25 speakers (12 female and 13 male). The sequences have an average duration of 65.66 seconds.
The raw SMPL-X motion data is retargeted offline into humanoid joint trajectories using GMR~\cite{araujo2025retargeting} combined with additional inverse kinematics (IK) optimization. 
While our formulation broadly applies to any articulated floating-base humanoid, our experiments and physical deployments focus on the Unitree G1 robot. 
Following official splits without cross-boundary windowing, audio and motion streams are aligned to their shared duration and floored to integer seconds prior to window sampling. 
We use English Speaker 2 (Scott) for our primary evaluation protocol and the full English dataset (English-all) for scalability analysis.
\begin{table*}[t]
\centering
\caption{All-speaker comparison on the BEAT2 test set.
BC uses the G1 protocol; L1Div uses world-space G1 FK.
FGD is reported in units of $10^{-2}$.
Fall and J-Limit are percentages.
MIBURI$^\dagger$ covers 249 of 265 test recordings.
}
\label{tab:main_all}
\scriptsize
\setlength{\tabcolsep}{3.0pt}
\begin{tabular*}{\linewidth}{@{\extracolsep{\fill}}l*{9}{c}@{}}
\toprule
\multicolumn{2}{c}{} & \multicolumn{3}{c}{Motion Generation} &
\multicolumn{5}{c}{Humanoid Tracking} \\
\cmidrule(lr){3-5}\cmidrule(lr){6-10}
Method & Causal & FGD$\downarrow$ ($\times 10^{-2}$) & BC$\uparrow$ &
L1Div$\rightarrow$ & MPJPE (mm)$\downarrow$ & $E_{\mathrm{vel}} (mm/frame)\downarrow$ &
$E_{\mathrm{acc}} (mm/frame^{2})\downarrow$ & Fall (\%)$\downarrow$ & J-Limit (\%)$\downarrow$ \\
\midrule
GT & -- & -- & 0.645 & 3.198 &
23.10 & 1.47 & 0.80 & 0.00 & 0.7 \\
\midrule
SemTalk~\cite{zhang2025semtalk} & \xmark &
8.504 & 0.680 & 6.123 &
61.09 & 1.98 & 0.93 & 9.81 & 12.08 \\
GestureLSM~\cite{gesturelsm} & \xmark &
7.057 & 0.687 & 1.319 &
\textbf{24.04} & \textbf{1.12} & \underline{0.89} &
\textbf{0.00} & \textbf{0.00} \\
RAG-Gesture~\cite{mughal2025retrieving} & \xmark &
12.682 & 0.649 & \underline{4.250} &
24.88 & \underline{1.70} & \textbf{0.45} &
\underline{0.38} & \underline{2.64} \\
MIBURI$^\dagger$~\cite{miburi} & \cmark &
\underline{5.558} & \textbf{0.781} & 8.115 &
30.37 & 2.10 & 1.01 & 0.80 & 5.22 \\
StreamTalk~\cite{zhang2026streamtalk} & \xmark &
\textbf{3.955} & 0.684 & \textbf{3.560} &
26.36 & 1.72 & 1.07 & \textbf{0.00} & \textbf{0.00} \\
\midrule
\textbf{\method{} (ours)} & \cmark &
8.234 & \underline{0.748} & 6.138 &
\underline{24.36} & 1.90 & 1.64 &
\textbf{0.00} & \textbf{0.00} \\
\bottomrule
\end{tabular*}
\vspace{-1.7em}
\end{table*}

For evaluation, we train a deterministic temporal autoencoder as the FGD feature extractor.
Speaker-2 and English-all evaluators are trained separately; their FGD values define different feature spaces and are never averaged or compared across scopes.

All motion-generation metrics for SpeechForcing are computed
from trajectories produced by the online streaming implementation.
For each test recording, audio is supplied incrementally, and
each update accesses only the available audio prefix.
The evaluated trajectory is formed by concatenating the committed motion outputs over the entire recording, rather than by generating the sequence with complete audio.
FGD uses non-overlapping 64-frame windows; if a tail remains, one final full window is aligned to the recording end.  
Beat Consistency (BC) uses the fixed training-set velocity normalizer and seven representative upper-body links.
BC trims 60 frames at each end.  
L1Div applies the per-record temporal-mean $L_1$ formula to world-space G1 FK body positions, including root-trajectory variation.  
In the all-speaker comparison, downstream execution is further
evaluated by MPJPE, velocity and acceleration errors, fall rate, and
joint-limit violation rate.
Across comparison and ablation tables, bold and underlined values denote the
best and second-best method results, respectively.  L1Div is ranked by its
absolute distance to the corresponding GT value.

\subsection{Implementation Details}

\begin{figure}
    \centering
    \includegraphics[width=\linewidth]{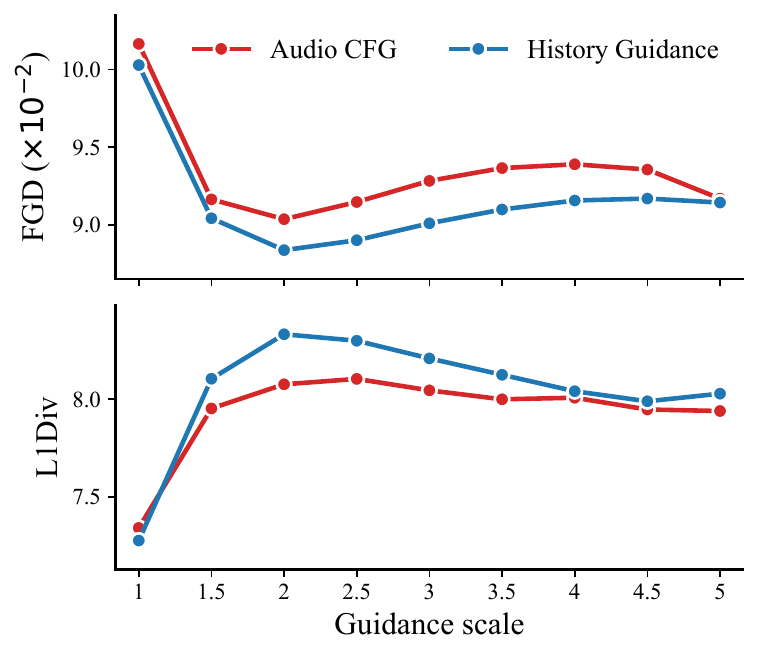}
    \vspace{-2em}
    \caption{Guidance-scale sensitivity for audio CFG and history-based CFG.
    We report FGD and L1Div under the same speaker-2 evaluation protocol.}
    \label{fig:guidance_sweep}
    \vspace{-2em}
\end{figure}

Motion is sampled at 30 Hz.  Our embodiment uses 29 actuated joints and 29
non-root links, giving the 223-D temporal kinematic feature in
Table~\ref{tab:representation}.  The causal VAE has encoder/decoder widths
160/512, latent width $d_z=4$, and temporal factor $R=4$.   OpenMOSS Nano is frozen and processes 48-kHz stereo audio into 16 codebooks of size 1024 at 12.5 Hz. 
The forcing transformer has 8 layers, width 1024, 8 heads,
and feed-forward width 2048; its causal audio context contains 45 tokens. 
We set $\lambda_{\mathrm{rec}}=0.5$,
$\lambda_{\mathrm{KL}}=10^{-5}$, $\lambda_h=1$, and use the fixed
per-component kinematic weights in the VAE training configuration.  The VAE
is trained for 30k steps, and the latent-only forcing model for 30k steps.  The
generator uses a five-latent forcing chunk and condition/history dropout of
0.1/0.5.  
The final configuration uses 10 Euler steps and history
guidance~\cite{ji2026discoforcing} with scale $w_h=2.5$, while
audio CFG is disabled. The guidance scale is selected based on
the speaker-2 sweep in Fig.~\ref{fig:guidance_sweep}.

\subsection{Comparison with Prior Work}

The speaker-2 comparison includes previous co-speech methods~\cite{beat,disco,diffsheg,emage,xu2024mambatalk,chen2024enabling,zhang2025semtalk,gesturelsm,miburi,zhang2026streamtalk}.  
The all-speaker
table additionally includes RAG-Gesture~\cite{mughal2025retrieving}.
Their human-space outputs are passed through the same GMR~\cite{araujo2025retargeting} retargeting and
evaluation pipeline. 
SpeechForcing instead produces robot-space trajectories directly through online streaming generation, without retargeting.
We label a method causal when it generates motion using
only the speech prefix available at each online update,
without access to ground-truth future motion or revision
of committed outputs.
Real-time throughput alone does not satisfy this definition.

As shown in Table~\ref{tab:main}, \method{} achieves the lowest FGD, a 53.3\% reduction relative to the next-best
baseline, SynTalker, indicating improved distributional fidelity.
It also attains the second-highest BC (0.807), demonstrating
strong rhythmic alignment between speech and generated motion.
Its L1Div (8.299) ranks third in proximity to GT (6.448),
although the motion variation remains higher than the reference.
Compared with the causal baseline MIBURI, \method{} achieves
lower FGD, higher BC, and an L1Div closer to GT, supporting its
effectiveness under the causal generation constraint.

In the all-speaker setting (Table~\ref{tab:main_all}), \method{}
achieves competitive FGD and BC
(0.748) among methods covering all 265 test recordings, without
speaker-ID conditioning or reliance on pretrained LLMs.

Without additional retargeting or IK optimization, \method{} achieves
the second-lowest MPJPE with no observed falls or joint-limit violations
under causal streaming.
Qualitative demonstrations further show continuous, natural-looking and expressive motion.
\begin{figure*}[t]
    \centering
    \includegraphics[width=\linewidth]{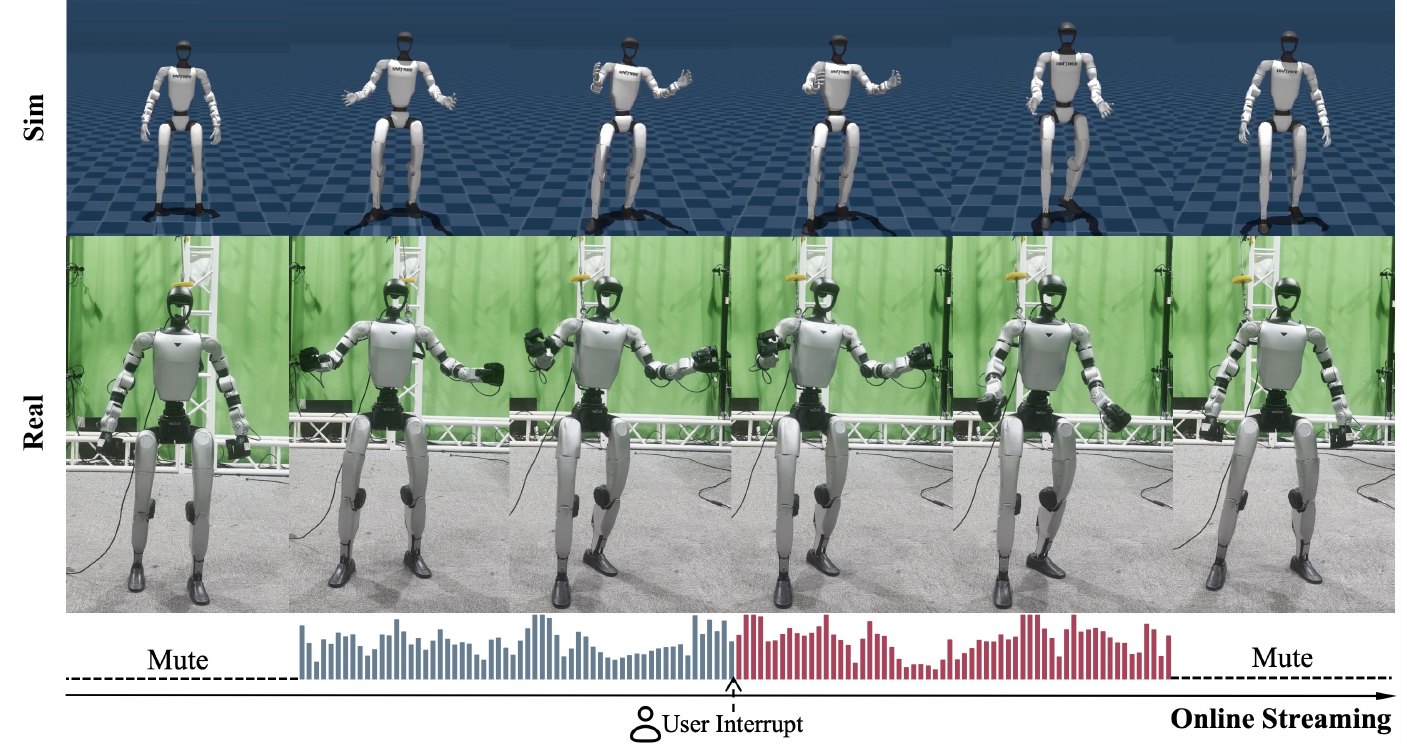}
    \vspace{-2em}
    \caption{Online streaming generation and physical deployment.
    Synchronized snapshots show the generated motion in simulation (top) and
    its execution on the physical humanoid (middle).  The streaming speech
    timeline (bottom) highlights an online user interruption between mute
    intervals.}
    \label{fig:results_robot}
    \vspace{-1em}
\end{figure*}

\begin{table}[t]
\centering
\caption{Ablations.  The selected
10-step 223-D \method{} row is the reference configuration. FGD is reported in units of $10^{-2}$. Best and
second-best results are shown in bold and underlined, respectively. Latency is reported in ms/frame.}
\label{tab:ablation}
\scriptsize
\setlength{\tabcolsep}{2.0pt}
\resizebox{\linewidth}{!}{%
\begin{tabular}{@{}llccccccc@{}}
\toprule
Variant & Rep. & Steps & Guidance &
FGD$\downarrow$ & BC$\uparrow$ &
L1Div$\rightarrow$ & Latency$\downarrow$ & FPS$\uparrow$ \\
\midrule
GT & -- & -- & -- & -- & 0.686 & 6.448 & -- & -- \\
\midrule
5-step sampling & 223-D & 5 & 2.5 & 11.730 & 0.794 &
\textbf{7.605} & \textbf{12.79} & \textbf{78.20} \\
100-step sampling & 223-D & 100 & 2.5 & 11.695 & 0.792 & 8.470 &
231.17 & 4.33 \\

\midrule
OMG feature & 125-D & 10 & 2.5 & 81.260 & \textbf{0.813} & 14.038 & 25.75 & 38.83 \\
KiMoDo feature & 417-D & 10 & 2.5 & 21.637 & \underline{0.809} & 2.808 &
\underline{22.73} & \underline{43.99} \\
\midrule
\textbf{\method{} (ours)} & 223-D & 10 & 2.5 & \textbf{8.902} &
0.807 & \underline{8.299} & 24.59 & 40.67 \\
\bottomrule
\end{tabular}%
}

\end{table}

\subsection{Ablation Study}

Table~\ref{tab:ablation} separates three controlled comparisons.  We vary the
Euler budget over 5, 10, and 100 steps; compare audio classifier-free guidance
(CFG) with history guidance at 10 steps; and
compare our temporal 223-D representation against OMG 125-D~\cite{huang2026omg}
and KiMoDo 417-D~\cite{rempe2026kimodo}.  History guidance replaces rather than stacks with audio CFG
in the current sampler.  The selected 10-step 223-D row is denoted as
\method{} (ours) and matches the history-guided setting with $w_h=2.5$ in
Table~\ref{tab:main}.  Guidance variants reuse the same trained checkpoints
and fixed test seeds, whereas each alternative
representation requires a separately trained VAE and generator.
All three representations are decoded to qpos and then projected into the same
frozen FGD evaluator space; raw FGD values from their native feature
spaces would not be directly comparable.  Runtime is reported as both latency
per generated frame and frames per second (FPS).
Among the tested sampling budgets, 10 steps gives the lowest FGD.  Reducing
the budget to 5 steps raises throughput to 78.20 FPS with a moderate FGD
increase, whereas 100 steps increases latency to 231.17 ms per frame without improving generation quality.

Fig.~\ref{fig:guidance_sweep} compares audio CFG with history-based guidance over scales from 1.0 to 5.0. History guidance consistently achieves lower FGD throughout the sweep. At $w_h=2.5$, it retains near-minimum FGD while bringing L1Div closer to GT than at $w_h=2.0$.
Larger scales yield further reductions in L1Div at the cost of
higher FGD. We therefore use $w_h=2.5$ as the default
history-guidance scale in the remaining experiments.

\begin{table}[t]
\centering
\caption{Streaming configuration and runtime measurements on an RTX 4090.}
\label{tab:runtime}
\small
\begin{tabular}{@{}lr@{}}
\toprule
Measurement & Value \\
\midrule
Additional post-token look-ahead & 0 ms \\
Audio acquisition interval & 80 ms \\
Nominal audio-token group rate & 12.5 Hz \\
Target motion-latent commit rate & 7.5 Hz \\
Nominal decoded motion frame rate & 30 Hz \\
\midrule
Mean time to first motion & 440.9 ms \\
Mean / P95 update latency & 102.2 / 181.9 ms \\
Update deadline-hit rate (133.3 ms) & 77.4\% \\
Real-time factor & 0.769 \\
Peak allocated GPU memory & 1.04 GB \\
\bottomrule
\end{tabular}
\vspace{-1em}
\end{table}
\subsection{Streaming and Robot Tracking}

Table~\ref{tab:runtime} summarizes the measured streaming performance of the
current online implementation on RTX 4090.  It introduces no additional look-ahead after
an audio token arrives.  With an 80-ms acquisition interval, the tokenizer
operates at 12.5 Hz, motion latents are committed at 7.5 Hz, and decoded motion
is delivered at 30 Hz.  The system produces its first motion after 440.9 ms;
subsequent updates require 102.2 ms on average and 181.9 ms at the 95th percentile.
77.4\% of updates finish within the target 133.3-ms interval, indicating that most updates meet the per-update deadline.
Its real-time factor of 0.769 indicates faster-than-real-time
execution, while peak allocated GPU memory remains 1.04 GB. 
Overall, these results demonstrate the efficiency of our method
for real-time streaming humanoid motion generation.

For deployment, decoded generalized coordinates $q_{1:T}$ are passed to the
same whole-body tracker used for retargeted references, with joint, velocity, and platform safety limits enabled. 
In the all-speaker tracking comparison of Table~\ref{tab:main_all}, GestureLSM obtains the lowest MPJPE (24.04) and velocity error (1.12), together with zero falls and joint-limit violations.
RAG-Gesture achieves the lowest acceleration error (0.45), but incurs 0.38\%
falls and 2.64\% joint-limit violations.  StreamTalk also records zero failures
on both safety measures, with an MPJPE of 26.36. 
SpeechForcing achieves the second-lowest MPJPE with no observed falls or joint-limit violations under causal streaming, without additional optimization.
Fig.~\ref{fig:results_robot} shows a representative sequence in
simulation and on the physical humanoid, including an online user interruption.

\section{Conclusion}
\label{sec:conclusion}

We present \method, a streaming speech-to-motion framework that treats the target humanoid as part of the generative model rather than as a downstream retargeting destination.  
Its 223-D humanoid motion representation combines generalized coordinates with forward-kinematic link geometry, while a causal
VAE and diffusion-forcing transformer progressively generate motion from
streaming neural audio tokens.  The embodiment-aware training objective and direct generalized-coordinate output connect motion generation to an existing whole-body tracking stack without an additional test-time retargeting stage.
Future work will improve state caching and tail latency, incorporate richer linguistic conditioning, extend training across humanoid morphologies, and more tightly couple generation with closed-loop whole-body control.

\bibliographystyle{IEEEtran}
\bibliography{reference}

\end{document}